\documentclass[letterpaper, 10 pt, conference]{ieeeconf}
\IEEEoverridecommandlockouts
\usepackage{amsmath,amssymb}
\usepackage{booktabs}
\usepackage{graphicx}
\usepackage{xcolor}
\usepackage{url}
\usepackage{cite}
\usepackage{tikz}
\usetikzlibrary{arrows.meta,positioning,calc}
\DeclareMathOperator{\clip}{clip}
\DeclareMathOperator{\diag}{diag}
\newcommand{\Cn}{C_{50}^{\mathrm{nom}}}
\newcommand{\umax}{u_{\max}}

\newcommand{\pend}[1]{\textcolor{red}{#1}}

\makeatletter
\newcommand{\num@get}[3]{\@ifundefined{num@#1#2@#3}{\textbf{??#3}\@latex@warning{Number #3 undefined}}{\csname num@#1#2@#3\endcsname}}
\newcommand{\N}[2][2]{\num@get{}{#1}{#2}}
\newcommand{\NS}[2][2]{\num@get{S}{#1}{#2}}
\newcommand{\NA}[2][2]{\num@get{A}{#1}{#2}}
\newcommand{\NP}[2][0]{\num@get{P}{#1}{#2}}
\makeatother
\InputIfFileExists{numbers}{}{}

\begin{document}

\title{\LARGE \bf

Lethe: A Physics-Initialized State-Space Policy for Closed-Loop Propofol Anesthesia}

\author{Ranan Venancio$^{1}$,  Lu\'{i}s Conde Bento$^{2}$, Lio Gonçalves$^{3}$  and Teresa Mendon\c{c}a$^{4}$
\thanks{$^{1}$Ranan Venancio is with the University of Tr\'{a}s-os-Montes and Alto Douro, Vila Real, Portugal.
        Email: {\tt\small al80100@alunos.utad.pt}}%
\thanks{$^{2}$Lu\'{i}s Conde Bento is with the Institute of Systems and Robotics, University of Coimbra,
        Coimbra, Portugal, and with the University of Leiria and Oeste, Leiria, Portugal. Email: {\tt\small luis.conde@ulo.pt}
}
\thanks{$^{3}$Lio Gon\c{c}alves is with the School of Science and Technology, University of Tr\'{a}s-os-Montes and Alto Douro, UTAD, Vila Real, Portugal and with the Institute for Systems and Computer Engineering, Technology and Science (INESC-TEC), Porto, Portugal.
            Email: {\tt\small lgoncalv@utad.pt}
}%
\thanks{$^{4}$Teresa Mendon\c{c}a Teresa Mendonça is with the Department of Mathematics, Faculty of Sciences, University of Porto, Porto, Portugal and with Mathematics Centre of the University of Porto (CMUP), Porto, Portugal. Email: {\tt\small tmendo@fc.up.pt} 
}
}

\maketitle
\thispagestyle{empty}
\pagestyle{empty}

\begin{abstract}
Learned controllers for closed-loop anesthesia are often compared with model-based baselines that lack information the learned policy
exploits implicitly, such as a model of the monitor delay. We ask where learning still adds value once that information is supplied. A
recurrent policy is trained through a differentiable simulation of BIS-guided propofol infusion over a randomized patient population and
compared on the same simulated patients with a ladder of model-based controllers given progressively more information, from a delay model
and nonlinear MPC to the patient's covariates. The learned policy has the
lowest overall cost; its relative gain is largest in maintenance, where its tracking error is \NP{x.main.jm_rel} lower than that of a
delay-aware multiple-model unscented Kalman filter. The patient's covariates remove about half of its advantage; the rest lies in tracking
potency changes and combined model errors. An ablation shows that starting the policy from the classical Kalman-filter-plus-LQR design is not
the source of the gain: a network trained without it does as well, if less reliably. Explicit delay models remain better under long
monitor delays.
\end{abstract}

\section{Introduction}
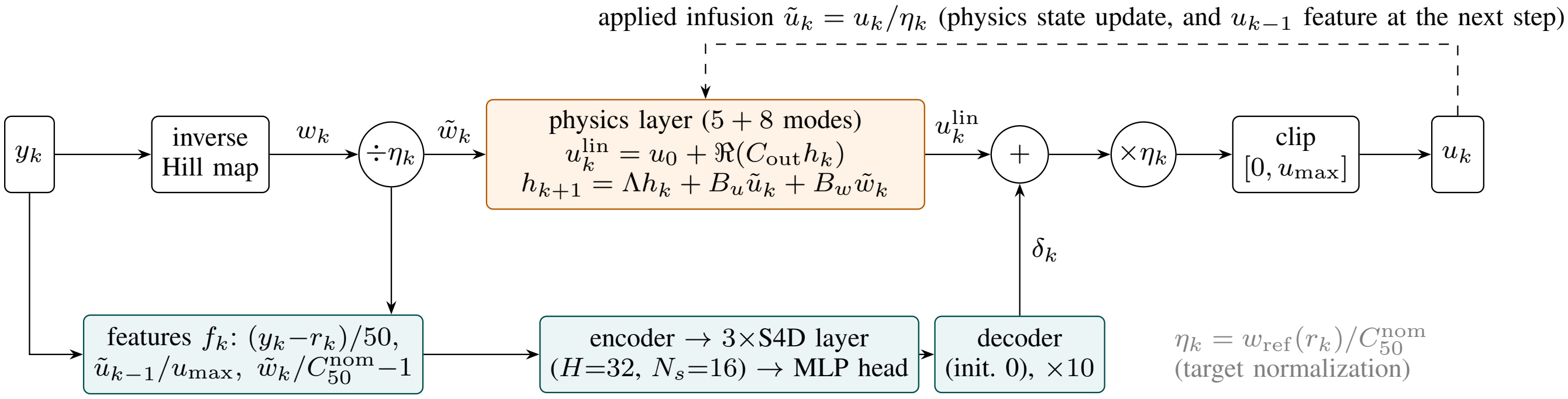
\begin{figure*}[t]
\centering
\resizebox{\textwidth}{!}{\begin{tikzpicture}[font=\footnotesize, >={Stealth[length=4pt]},
  blk/.style={draw, rounded corners=2pt, align=center, minimum height=8mm, inner sep=3pt, fill=white},
  phys/.style={blk, fill=orange!10, draw=orange!70!black},
  res/.style={blk, fill=teal!8, draw=teal!60!black},
  op/.style={draw, circle, inner sep=1pt, minimum size=6mm}]
% top row: physics branch
\node[blk] (y) at (0,0) {$y_k$};
\node[blk] (hill) at (1.9,0) {inverse\\Hill map};
\node[op] (div) at (3.8,0) {$\div\eta_k$};
\node[phys, minimum width=46mm] (lin) at (7.1,0) {physics layer ($5+8$ modes)\\[1pt]$u^{\mathrm{lin}}_k=u_0+\Re(C_{\mathrm{out}}h_k)$\\
  $h_{k+1}=\Lambda h_k+B_u\tilde u_k+B_w\tilde w_k$};
\node[op] (sum) at (10.4,0) {$+$};
\node[op] (mul) at (11.7,0) {$\times\eta_k$};
\node[blk] (clip) at (13.3,0) {clip\\$[0,\umax]$};
\node[blk] (u) at (15.0,0) {$u_k$};
% bottom row: residual branch
\node[res] (feat) at (2.35,-2.1) {features $f_k$:\ $(y_k{-}r_k)/50,$\\$\tilde u_{k-1}/\umax,\ \tilde w_k/\Cn{-}1$};
\node[res] (s4) at (7.35,-2.1) {encoder $\to$ $3\times$S4D layer\\($H{=}32$, $N_s{=}16$) $\to$ MLP head};
\node[res] (dec) at (10.4,-2.1) {decoder\\(init.\ 0), $\times10$};
\draw[->] (y) -- (hill);
\draw[->] (hill) -- node[above]{$w_k$} (div);
\draw[->] (div) -- node[above]{$\tilde w_k$} (lin);
\draw[->] (lin) -- node[above]{$u^{\mathrm{lin}}_k$} (sum);
\draw[->] (sum) -- (mul);
\draw[->] (mul) -- (clip);
\draw[->] (clip) -- (u);
\draw[->] (y.south) -- (y.south |- feat.north) |- (feat);
\draw[->] (div.south) -- (div.south |- feat.north);
\draw[->] (feat) -- (s4);
\draw[->] (s4) -- (dec);
\draw[->] (dec) -- node[right]{$\delta_k$} (sum);
\draw[->, dashed] (u.north) -- ++(0,0.75) -| node[pos=0.25, above]{applied infusion $\tilde u_k=u_k/\eta_k$ (physics state update, and $u_{k-1}$ feature at the next step)} (lin.north);
\node[text=gray, align=left, anchor=west] at (11.9,-2.1) {$\eta_k=w_{\mathrm{ref}}(r_k)/\Cn$\\(target normalization)};
\end{tikzpicture}}
\caption{The Lethe policy. The physics layer (orange) is the prior Kalman-predictor-plus-LQR compensator in modal form (5 modes), plus 8 extra
modes with zero output at initialization; all modes and gains are trainable. The residual network (teal) has a zero-initialized decoder, so at
initialization $u_k=\clip(\eta_ku^{\mathrm{lin}}_k)$, which is exactly the prior compensator. Both branches work in target-normalized units
(tilde). The applied, clipped infusion is fed back to the physics layer, which provides anti-windup.}\label{fig:arch}
\end{figure*}

Closed-loop propofol delivery guided by the bispectral index (BIS) has been studied for two decades, from PID and rule-based controllers tested in
patients \cite{struys2001,absalom2002,vanheusden2014} to robust and model-predictive designs \cite{dumont2009,ionescu2008} and reinforcement
learning \cite{padmanabhan2015,schamberg2022}. It is a compact benchmark for control under uncertainty: a positive, saturating input; a Wiener
plant (linear pharmacokinetics, PK, followed by a static Hill map) whose parameters vary several-fold between patients and drift within a case; a
noisy and possibly delayed monitor; and asymmetric errors, since BIS below 40 is worse than BIS above target.

Comparisons between learned and model-based controllers are easy to get wrong. A policy trained on a randomized population learns, implicitly,
the monitor delay, the noise level and the spread of patients; a baseline designed on the nominal model knows none of these. In our setting a
UKF with LQR and no delay model has twice the cost of the learned policy, almost entirely because of the delay. To our knowledge, no study has
measured how much of a learned controller's advantage survives once the model-based side receives the same prior information. That is the
question of this paper.

The model-based side has a strong literature to draw on. PID control has been individualized by identifying the patient during induction
\cite{soltesz2011,soltesz2013}; minimally parameterized Wiener models have been identified online \cite{silva2014}; and banks of extended
Kalman filters or moving-horizon estimators have been combined with MPC for propofol and remifentanil \cite{aubouin2023mmpc,aubouin2024cce}.
Our multiple-model and moving-horizon baselines follow these lines, with a delay hypothesis per model. Open patient simulators make such
comparisons reproducible \cite{ionescu2021,aubouin2023pas}. Learned corrections on top of a base controller have also been designed with
closed-loop stability by construction \cite{saccani2026}; we return to this in Section~\ref{sec:discussion}.

The learned controller, \emph{Lethe} (Fig.~\ref{fig:arch}), is trained end to end through a simulated closed loop over a broad randomized
population \cite{suh2022}. Before training it is the classical Kalman-predictor-plus-LQR controller for the average patient, and a neural network
beside it starts with zero output. It sees only the monitor reading: it is never told a patient's parameters, delay or noise level.

\paragraph*{Contributions}
(i) A paired comparison, on the same 2000 simulated patients per scenario, with a ladder of model-based controllers given progressively more
information, which attributes the learned advantage (Section~\ref{sec:ladder}). (ii) An ablation of the policy's two branches, which shows
that the physics initialization makes training reliable but is not the source of the advantage (Section~\ref{sec:ablation}). (iii) Results
over 250-minute cases, outside the training ranges and on embedded processors. Implementation details and further results are in the
supplementary material and the public repository ({\tt\scriptsize{https://github.com/ulo-robotics/HypnoticDepthControl}}).

\section{Problem}\label{sec:problem}

\subsection{Simulated patients}
The plant is the Schnider three-compartment PK model \cite{schnider1998} with an effect site, followed by a Hill map from effect-site
concentration $c_e$ to BIS,
\begin{equation}
b_k=E_0-E_{\max}\,\frac{c_{e,k}^{\gamma}}{c_{e,k}^{\gamma}+C_{50,k}^{\gamma}},
\end{equation}
sampled every 5~s, with the infusion $u_k\in[0,100]$~mg/min. Each patient draws its own PK (log-normal, 20\% per parameter, plus a correlated
shift), potency $C_{50}$ (30\%), Hill shape $(\gamma,E_0,E_{\max})$, a slow random drift of $C_{50}$, surgical stimuli (steps of $C_{50}$ up or
down), a monitor delay of 0--60~s and a measurement noise level of 1.5--5 BIS that may change. Episodes start from an awake patient, so they
contain induction and maintenance; the target is 45--60 and may step.

\subsection{Scenarios and metrics}
Ten validation scenarios each change one factor from a nominal patient: stimuli, fast drift, a delay of 30 or 60~s, a wide range of $\gamma$, a
PK shift, a target range, target steps and noise steps. The eleventh, \emph{mixed}, is the training distribution, with all factors at once.

All metrics are computed on the true BIS. The tracking error $J$ and the penalty $V$ on BIS below 40 are
\begin{equation}
J=\tfrac1N\textstyle\sum_k(b_k-r_k)^2,\qquad V=\tfrac1N\sum_k(40-b_k)_+^2,
\end{equation}
with $r_k$ the target. $J_{\mathrm{ind}}$ and $J_m$ are $J$ over the induction ($t\le10$~min) and over the maintenance that follows. One
number ranks the controllers: the score
\begin{equation}\label{eq:score}
S=\frac{\sum_s w_s(\bar J_s+2\bar V_s)}{\sum_s w_s},
\end{equation}
the mean over scenarios $s$ of the patients' mean $J+2V$, with the nominal and mixed scenarios counted twice. Lower is better for $J$, $V$ and
$S$. Induction dominates them: \NP{x.main.ind_share_min}--\NP{x.main.ind_share_max} of $J$ comes from the first 10 minutes. We therefore also
report the maintenance phase on its own, with $J_m$ and with the performance measures of Varvel et al.\ \cite{varvel1992} on the error
$\mathrm{PE}_k=100\,(b_k-r_k)/r_k$: per patient, MDPE (the median PE, a bias), MDAPE (the median $|\mathrm{PE}|$, an inaccuracy) and wobble
(the median $|\mathrm{PE}-\mathrm{MDPE}|$, the variability), averaged over patients.

\section{Controllers}\label{sec:method}

\subsection{The learned policy}
Fig.~\ref{fig:arch} shows the structure. At every step the policy receives the measured BIS $y_k$, the target $r_k$ (and $r_{k-1}$) and its own
previous infusion, and returns $u_k$. A \emph{physics branch} is, at initialization, the classical model-based controller for the average
patient; a \emph{residual network} adds a correction that starts at zero.

\paragraph*{Hill inversion} With the nominal potency $\Cn=4.5~\mu$g/mL and Hill shape $(\gamma,E_0,E_{\max})=(2,100,100)$, the reading is mapped to
\begin{equation}\label{eq:hillinv}
w_k=\min\!\Bigl(\Cn\Bigl(\frac{\varsigma_k}{1-\varsigma_k}\Bigr)^{1/\gamma},\,3\Cn\Bigr),
\end{equation}
with $\varsigma_k=\clip\bigl((E_0-y_k)/E_{\max},\,10^{-3},\,1-10^{-3}\bigr)$.
For a noise-free reading and the nominal shape, $w_k=(\Cn/C_{50,k-d})\,c_{e,k-d}$: the Wiener plant becomes linear PK observed through an
unknown, slowly drifting gain $\Cn/C_{50}$, plus the delay $d$.

\paragraph*{The prior compensator} We write the gain mismatch as an additive state, $w=c_e+\vartheta$ with $\vartheta=(\Cn/C_{50}-1)c_e$, a
random walk. On the nominal discretized PK $(A_d,B_d)$, the design model for $z=(x^\top,\vartheta)^\top\in\mathbb R^5$, $x$ the four PK
concentrations, is
\begin{align}
z_{k+1}&=\underbrace{\begin{pmatrix}A_d&0\\0&1\end{pmatrix}}_{A_5}z_k+\underbrace{\begin{pmatrix}B_d\\0\end{pmatrix}}_{B_5}u_k+\omega_k,\nonumber\\
w_k&=\underbrace{(0\ 0\ 0\ 1\ 1)}_{C_5}z_k+v_k,
\end{align}
with $\omega_k\sim\mathcal N(0,\diag(q_x\mathbf 1_4,(\Cn)^2q_\vartheta))$ and $v_k\sim\mathcal N(0,R_w)$, the BIS noise mapped through the Hill
slope and scaled by $\kappa^2$. The steady-state one-step predictor gain is $\mathcal L=A_5PC_5^\top(C_5PC_5^\top+R_w)^{-1}$, $P$ the solution
of the filtering Riccati equation. LQR on $(A_d,B_d)$ with the stage cost $(c_e-c^\star)^2+\rho_{\mathrm{lqr}}(u-u^\star)^2$ gives the gain
$K$. To bring $w$ to $\Cn$ the effect site must reach $c^\star=\Cn-\hat\vartheta$; with $Cl_1$ the elimination clearance, the steady-state
infusion for a uniform concentration $c$ is $Cl_1c$, so $u_k=Cl_1c^\star_k+K(c^\star_k\mathbf 1-\hat x_k)=u_0-\bar K\hat z_k$, with
$\bar K=(K,\,Cl_1+K\mathbf 1)$ and $u_0=(Cl_1+K\mathbf 1)\Cn$. Predictor and control law together are a five-state linear compensator:
\begin{equation}
\hat z_{k+1}=(A_5-\mathcal LC_5)\hat z_k+B_5u_k+\mathcal Lw_k,\qquad u_k=u_0-\bar K\hat z_k.
\end{equation}
Its four design weights $(q_\vartheta,\kappa,\rho_{\mathrm{lqr}},q_x)$ are part of the searched training configuration.

\paragraph*{Modal form} Diagonalizing $A_5-\mathcal LC_5=V\Lambda V^{-1}$ and setting $h=V^{-1}\hat z$ gives the physics branch,
\begin{equation}\label{eq:modal}
h_{k+1}=\Lambda h_k+B_u\tilde u_k+B_w\tilde w_k,\qquad u^{\mathrm{lin}}_k=u_0+\Re(C_{\mathrm{out}}h_k),
\end{equation}
with $B_u=V^{-1}B_5$, $B_w=V^{-1}\mathcal L$, $C_{\mathrm{out}}=-\bar KV$, all trainable. The poles are stored as
$\lambda_j=\exp(-e^{a_j}+\mathrm ib_j)$, so $|\lambda_j|<1$ throughout training. Eight further modes with zero output gain give training extra
slow memory without changing the initial policy. For a target $r_k$ other than 50 the branch works in normalized units: with
$\eta_k=w_{\mathrm{ref}}(r_k)/\Cn$, $w_{\mathrm{ref}}$ the inverse Hill map of the target, it receives $\tilde w_k=w_k/\eta_k$ and
$\tilde u_k=u_k/\eta_k$ and its output is multiplied by $\eta_k$; since the PK are linear, it then regulates to the new target.

\paragraph*{Residual network and policy} The network maps three features, the scaled tracking error, the previous normalized infusion and
$\tilde w_k/\Cn-1$, through an encoder, three diagonal complex state-space (S4D) layers \cite{gu2022s4d} with memories bounded at 30 minutes, and
an MLP head to a scalar $\delta_k$. The infusion is
\begin{equation}\label{eq:policy}
u_k=\clip\bigl(\eta_k\,[\,u^{\mathrm{lin}}_k+10\,\delta_k\,],\ 0,\ \umax\bigr),
\end{equation}
and the physics state advances with the applied, clipped infusion (anti-windup). The decoder starts at zero, so the untrained policy is the prior
compensator. Lethe has 15\,274 parameters and no clock input.

\paragraph*{Training} The simulator is differentiable, so the closed-loop cost (the squared tracking error, a penalty on BIS below 40 and a
small infusion penalty) is minimized directly, by back-propagation through whole episodes, on 512 new patients per iteration; each patient's
gradient is clipped to four times the batch median. The training configuration (optimizer, schedule, loss weights, network size and the four
design weights) was chosen by a search over 1025 configurations with successive halving \cite{jamieson2016,li2018hyperband} on 30-minute
episodes (2.8~GPU-hours). The nine final models were fine-tuned for 3000 iterations on episodes of 30 to 120 minutes, and the best on fresh
validation patients is Lethe. Each stage scores on patients it shares with no other stage. The supplementary material gives the gradient
computation and the search.

\subsection{The model-based ladder}
Each model-based controller adds information or structure to the one before it. All use the same population prior as Lethe (nominal PK and
Hill shape, the training range of the delay) and certainty-equivalent control.
\begin{itemize}
\item \textbf{UKF+LQR}: an unscented Kalman filter \cite{julier1997} estimating the PK state and $C_{50}$, with LQR; no delay model.
\textbf{UKF+LQR+$\gamma$} also estimates the Hill slope.
\item \textbf{UKF-MM}: a bank of seven UKFs, one per assumed delay (0--60~s), each with a Smith predictor \cite{smith1957}, mixed by their
innovation likelihoods \cite{athans1977}, each estimating its measurement noise online \cite{sagehusa1969}.
\item \textbf{MPC-MM}: UKF-MM's estimates with a nonlinear MPC \cite{rawlings2017} (5-min horizon, cost averaged over the delay hypotheses) in
place of LQR, solved by IPOPT \cite{wachter2006} via CasADi \cite{andersson2019}.
\item \textbf{MHE+NMPC}: moving-horizon estimation \cite{rao2003} of the state, $C_{50}$, the Hill slope, the effect-site rate and $E_0$ per delay
hypothesis, with the same NMPC.
\item \textbf{With covariates}: UKF-MM and MPC-MM initialized with the patient's individual PK (the inter-individual part of the draw), as a
perfect covariate model would predict it; a second variant knows half of the deviation from nominal. A scenario's PK shift, $C_{50}$, the Hill
shape, the delay and the noise remain unknown.
\end{itemize}
LQR on the true state and $C_{50}$ (\emph{full information}) is a reference that needs no estimation, not a bound. The baselines were tuned far
less than Lethe, each on patients of its own: UKF-MM's four settings for the score $S$; MPC-MM's horizon (2.5, 5 or 10~min) and input-move
weight (four values) by a grid of twelve runs, also for $S$ over all validation scenarios; MHE+NMPC's arrival, population and hypothesis
weights by hand, in a few rounds of variants on the nominal and mixed scenarios, then frozen.

\paragraph*{Protocol} Each scenario has 2000 fresh patients (500 for 250-minute episodes), drawn with a key used for nothing else and run through
\emph{every} controller, so all differences are paired. We report 95\% confidence intervals of paired mean differences and the share of patients
on which Lethe is better.

\section{Results}\label{sec:results}

\begin{table*}[t]
\centering\footnotesize
\caption{30-minute episodes, 2000 patients per scenario, the same patients for every controller: mean $J$ per scenario (bold: best causal
controller) and Lethe $-$ UKF-MM for the induction and maintenance errors (paired mean, 95\% CI). Below: the score $S$ \eqref{eq:score} and the
Varvel measures of maintenance, weighted over scenarios like $S$.}\label{tab:main}
\begin{tabular}{lrrrrrrrr}
\toprule
 & \multicolumn{6}{c}{$J$} & \multicolumn{2}{c}{Lethe$-$UKF-MM}\\
\cmidrule(lr){2-7}\cmidrule(lr){8-9}
scenario & Lethe & UKF+LQR & UKF-MM & MPC-MM & MHE+NMPC & full info. & $J_{\mathrm{ind}}$ & $J_m$\\
\midrule
nominal & 69.2 & \textbf{68.9} & 70.2 & 70.9 & 71.2 & 66.6 & $-$2.4$\pm$0.2 & $-$0.36$\pm$0.02\\
stimulus & 72.2 & \textbf{71.7} & 74.9 & 75.9 & 76.2 & 69.2 & $-$3.1$\pm$0.2 & $-$2.50$\pm$0.13\\
fast drift & \textbf{86.5} & 87.5 & 90.0 & 91.6 & 92.1 & 83.5 & $-$4.0$\pm$0.3 & $-$3.28$\pm$0.14\\
delay 30 s & \textbf{82.0} & 146.5 & 82.9 & 82.5 & 83.6 & 66.3 & $-$2.0$\pm$0.9 & $-$0.41$\pm$0.05\\
delay 60 s & \textbf{84.4} & 332.0 & 87.6 & 86.5 & 88.2 & 66.5 & $-$8.3$\pm$1.3 & $-$0.54$\pm$0.11\\
wide $\gamma$ & \textbf{80.9} & 87.1 & 81.0 & 82.2 & 82.2 & 72.8 & +0.8$\pm$0.8 & $-$0.56$\pm$0.04\\
PK shift & \textbf{74.7} & 75.3 & 76.8 & 77.9 & 77.6 & 70.0 & $-$5.2$\pm$0.6 & $-$0.60$\pm$0.08\\
target range & 62.5 & \textbf{62.1} & 63.1 & 63.7 & 63.9 & 59.6 & $-$1.1$\pm$0.3 & $-$0.36$\pm$0.02\\
target steps & 64.8 & \textbf{64.3} & 65.3 & 66.0 & 66.4 & 61.6 & $-$0.9$\pm$0.3 & $-$0.36$\pm$0.02\\
noise steps & 71.3 & \textbf{70.8} & 71.7 & 72.4 & 73.6 & 67.1 & $-$0.2$\pm$0.4 & $-$0.41$\pm$0.02\\
mixed (hard) & \textbf{88.0} & 238.2 & 101.0 & 101.9 & 98.4 & 61.6 & $-$23.5$\pm$3.3 & $-$7.75$\pm$1.32\\
\midrule
score $S$ & \textbf{78.28} & 161.66 & 83.03 & 83.46 & 82.93 & 67.41 & $-$5.8$\pm$0.5 & $-$1.94$\pm$0.20\\
MDPE, \% & 0.5 & $-$2.6 & 0.1 & \pend{--} & \pend{--} & $-$0.1 & & \\
MDAPE, \% & 3.3 & 5.9 & 3.6 & \pend{--} & \pend{--} & 2.4 & & \\
wobble, \% & 3.1 & 5.5 & 3.5 & \pend{--} & \pend{--} & 2.4 & & \\
\bottomrule
\end{tabular}

\end{table*}

\subsection{Overall: where Lethe is better}
Lethe has the best score of the causal controllers (Table~\ref{tab:main}), \N{e.main.score.policy}, lower by
$\NA{e.main.UKF-MM.d}\pm\N{e.main.UKF-MM.ci}$ than UKF-MM (Lethe better on \NP{e.main.UKF-MM.win} of patients),
$\NA{e.main.MPC-MM.d}\pm\N{e.main.MPC-MM.ci}$ than MPC-MM and $\NA{e.main.MHE+NMPC.d}\pm\N{e.main.MHE+NMPC.ci}$ than MHE+NMPC. Training is worth
\NA[0]{e.main.prior.d} points over its own untrained classical controller (\N[1]{e.main.prior.score}).

Lethe is not the best in every scenario. Without a monitor delay the naive UKF+LQR is slightly better (nominal, stimulus, both target scenarios
and noise steps: \N[0]{x.main.naive_beats} of the ten single-factor scenarios, by at most \N[1]{x.main.naive_gap_max}), and UKF+LQR+$\gamma$
ties Lethe under a wide Hill slope. There, Lethe and the delay-aware controllers pay for robustness to a delay that is absent; with a delay,
UKF+LQR fails. Against UKF-MM the margin is small in single-factor scenarios and large in the mixed one, where it comes from the tail of hard
patients: the time below BIS 40 is halved (\N{e.main.policy_low.mixed_hard}\% against \N{e.main.UKF-MM.low.mixed_hard}\%).

\begin{figure}[t]
\centering
\includegraphics[width=\columnwidth]{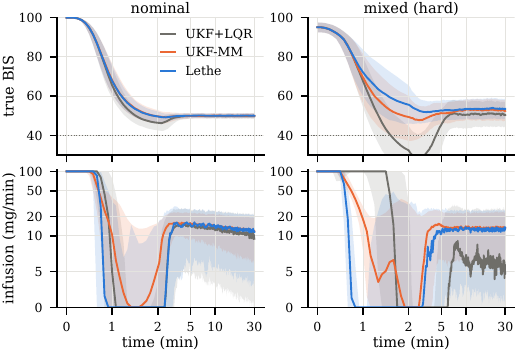}
\caption{True BIS and infusion over 30 minutes: median and interquartile range over the 2000 patients of Table~\ref{tab:main}.}\label{fig:traces}
\end{figure}

Most of each controller's error is induction, but Lethe's relative gain is largest in maintenance: its $J_m$ is \NP{x.main.jm_rel} lower than
UKF-MM's, while its induction error is only a few percent lower. Fig.~\ref{fig:traces} shows the closed loops. In the mixed scenario Lethe ends
the induction bolus earlier and its median BIS undershoots less than UKF-MM's; UKF+LQR, misled by the delay, overdoses.
In maintenance Lethe's MDAPE is \N[1]{e.varvel.mdape.policy}\% against \N[1]{e.varvel.mdape.UKF-MM}\% for UKF-MM and its wobble
\N[1]{e.varvel.wobble.policy}\% against \N[1]{e.varvel.wobble.UKF-MM}\%; its median error is slightly above target (MDPE
$\NS[1]{e.varvel.mdpe.policy}\%$), on the light side, where UKF-MM's is close to zero.

\subsection{The ladder: what the model-based controllers are missing}\label{sec:ladder}
\begin{figure}[t]
\centering
\includegraphics[width=\columnwidth]{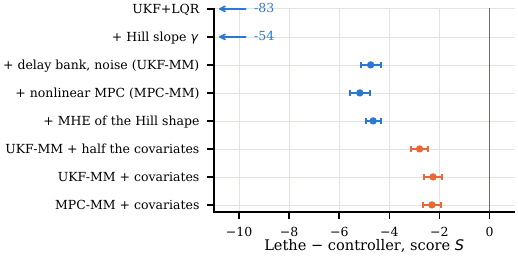}
\caption{Lethe $-$ each model-based controller in score $S$ (paired mean, 95\% CI; negative: Lethe better). Blue: the ladder with population
PK; orange: initialized with the patient's covariates. The same patients as Table~\ref{tab:main}.}\label{fig:ladder}
\end{figure}

Fig.~\ref{fig:ladder} gives Lethe's margin over each rung. The delay model is the largest step: from UKF+LQR to UKF-MM the margin shrinks
from \NA[0]{e.main.UKF+LQR.d} points to \NA{e.main.UKF-MM.d}. Planning does not shrink it further: MPC-MM is better than UKF-MM only under delay.
Estimating more of the model does not either: MHE+NMPC is the best of the three in the mixed scenario but loses in most single-factor ones,
where three more estimated parameters add variance.

What closes the gap is the patient's PK. Initialized with the patient's covariates, UKF-MM and MPC-MM score \N{e.cov.UKF-MM cov1.score} and
\N{e.cov.MPC-MM cov1.score}, and \NP{x.cov.closed} of Lethe's margin over UKF-MM disappears. Lethe was never told the PK; it adapts to it from
the closed-loop response. The covariate-informed observers match Lethe on single, well-modelled perturbations (within
$\pm\N[1]{x.cov.well_modelled}$) and are better under the 30-s delay (MPC-MM also under the 60-s one) and a wide Hill slope. Lethe stays better where covariates cannot help:
when the potency changes during the case (stimuli, fast drift), under a PK shift that no covariate model knows, and above all when errors
combine (mixed: $\N[1]{e.cov.UKF-MM cov1.per.mixed_hard.d}\pm\N[1]{e.cov.UKF-MM cov1.per.mixed_hard.ci}$ against UKF-MM with covariates).

\subsection{Ablation: the physics initialization}\label{sec:ablation}
The ablation will test if the network takes advantage of  the physics initialization. With the selected configuration and the same two-stage training (5700
iterations on 30-minute episodes, then the fine-tuning) we trained three seeds each of the physics branch alone (the network frozen at zero
output), the network alone (the physics output zeroed and frozen, the decoder randomly initialized) and both, the full policy retrained as a
control. Table~\ref{tab:ablation} evaluates them on the patients of Table~\ref{tab:main}.

The physics branch alone improves on its untrained design but stays far behind UKF-MM and the MPC baselines: a linear time-invariant
compensator, even a trained one, does not explain the result. The network without the physics initialization matches the full policy at
30 minutes (\N{e.abl.nophys.s30.mean} against \N{e.abl.full.s30.mean}), out of the training range and over 250 minutes, where it is even
better under the 60-s delay ($J_m$ \N[1]{e.abl.nophys.j60.mean} against \N[1]{e.abl.policy.j60.mean} for Lethe and
\N[1]{e.abl.UKF-MM.j60.mean} for UKF-MM). But \N[0]{x.abl.nophys_failed} of its \N[0]{e.abl.nophys.n} seeds never learned to dose: with a zero physics
output the untrained policy gives almost no drug, and the clip at zero passes no gradient where the random decoder does not dose. The physics
initialization, then, makes training start from a working controller; it does not make a better one.

\begin{table}[t]
\centering\footnotesize
\caption{Branch ablation with the same configuration and training budget, three seeds per arm: mean over the seeds that trained (in
parentheses, max $-$ min). Out of range: mean $J$ over the eleven stress scenarios. The same patients as Table~\ref{tab:main}.}\label{tab:ablation}
\resizebox{\columnwidth}{!}{\begin{tabular}{lrrrr}
\toprule
policy & $S$, 30 min & out of range & $S$, 250 min & seeds\\
\midrule
physics, untrained & 110.36 & 107.6 & 28.77 & \\
physics only & 97.99 {\scriptsize(0.13)} & 107.6 {\scriptsize(0.7)} & 23.50 {\scriptsize(0.39)} & 3/3\\
network only & 78.26 {\scriptsize(0.13)} & 86.6 {\scriptsize(0.0)} & 16.26 {\scriptsize(0.03)} & 2/3\\
both (retrained) & 78.58 {\scriptsize(0.67)} & 87.2 {\scriptsize(1.4)} & 16.46 {\scriptsize(0.06)} & 3/3\\
\midrule
Lethe (selected model) & 78.28 & 86.4 & 16.45 & \\
UKF-MM & 83.03 & 90.8 & 18.67 & \\
\bottomrule
\end{tabular}
}
\end{table}

\subsection{Outside the training range and over long cases}
On stress scenarios outside the training ranges Lethe is better where the plant leaves its range (Hill slope 1 or 6, PK shift 0.9, everything
out of range at once: $\N[1]{s.eval.UKF-MM.per.everything_ood.diff}\pm\N[1]{s.eval.UKF-MM.per.everything_ood.ci}$) and ties when only the target
moves. It is worse under unfamiliar noise ($\sigma_y=8$: $\NS[1]{s.eval.UKF-MM.per.noise_8.diff}\pm\N[1]{s.eval.UKF-MM.per.noise_8.ci}$), where
UKF-MM's online noise estimate pays off; training never saw noise above $\sigma_y=5$.

\begin{figure}[t]
\centering
\includegraphics[width=\columnwidth]{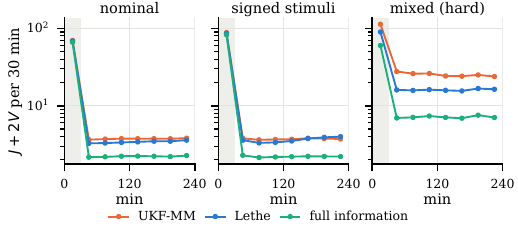}
\caption{Cost per 30-minute segment over 250-minute episodes (log scale; shaded: the 30-minute search horizon), 300 patients per scenario,
the same patients for every controller.}\label{fig:long}
\end{figure}

Over 250-minute cases (Table~\ref{tab:long}, Fig.~\ref{fig:long}) Lethe's cost per 30-minute segment stays flat, and it scores
\N{e.long.score.policy} against \N{e.long.score.UKF-MM} for UKF-MM ($\N{e.long.UKF-MM.d}\pm\N{e.long.UKF-MM.ci}$), with the lower maintenance error
in ten of eleven scenarios. The exception is the 60-s delay, where UKF-MM's explicit delay model keeps a lower error over long maintenance
($\NS[1]{e.long.UKF-MM.per.delay_60s.d}\pm\N[1]{e.long.UKF-MM.per.delay_60s.ci}$). The MPC baselines behave like the observer they share
(\N{e.long.score.MPC-MM} and \N{e.long.score.MHE+NMPC}) and are also better than Lethe only under the 60-s delay.

\begin{table*}[t]
\centering\footnotesize
\caption{250-minute episodes, 500 patients per scenario: maintenance error $J_m$ ($t>10$~min) and the paired difference Lethe $-$ UKF-MM; last
row the score $S$ over the whole episode. The search winner is the model before fine-tuning on long episodes.}\label{tab:long}
\begin{tabular}{lrrrrrrrr}
\toprule
scenario & Lethe & search winner & UKF-MM & MPC-MM & MHE+NMPC & full info. & Lethe$-$UKF-MM & win\\
\midrule
nominal & \textbf{3.41} & 3.48 & 3.72 & 3.92 & 6.12 & 2.19 & $-$0.31$\pm$0.03 & 92\%\\
stimulus & \textbf{3.90} & 4.06 & 4.25 & 4.66 & 8.57 & 2.51 & $-$0.34$\pm$0.04 & 85\%\\
fast drift & \textbf{21.60} & 22.65 & 25.38 & 26.56 & 30.87 & 21.46 & $-$3.78$\pm$0.18 & 100\%\\
delay 30 s & \textbf{6.29} & 8.70 & 6.64 & 6.84 & 8.48 & 2.19 & $-$0.35$\pm$0.05 & 78\%\\
delay 60 s & 11.60 & 43.95 & \textbf{9.47} & 9.65 & 10.89 & 2.17 & +2.13$\pm$0.14 & 3\%\\
wide $\gamma$ & \textbf{5.27} & 5.52 & 5.97 & 6.69 & 8.48 & 4.08 & $-$0.70$\pm$0.07 & 93\%\\
PK shift & \textbf{3.55} & 3.65 & 3.93 & 4.16 & 6.91 & 2.29 & $-$0.38$\pm$0.05 & 89\%\\
target range & \textbf{3.32} & 3.38 & 3.60 & 3.78 & 5.80 & 2.13 & $-$0.27$\pm$0.02 & 90\%\\
target steps & \textbf{3.44} & 3.51 & 3.74 & 3.92 & 5.94 & 2.24 & $-$0.30$\pm$0.02 & 91\%\\
noise steps & \textbf{4.01} & 4.07 & 4.31 & 4.52 & 7.59 & 2.19 & $-$0.29$\pm$0.02 & 93\%\\
mixed (hard) & \textbf{17.01} & 30.86 & 23.28 & 24.57 & 22.76 & 7.97 & $-$6.27$\pm$2.59 & 76\%\\
\midrule
score $S$ & \textbf{16.45} & 21.86 & 18.67 & 19.18 & 20.42 & 12.36 & $-$2.22$\pm$0.67 & 94\%\\
\bottomrule
\end{tabular}

\end{table*}

\subsection{Cost on embedded processors}
Compiled on the boards themselves (Raspberry Pi 4 and 5, Jetson Nano CPU, one core), Lethe's C++ step takes
\N[0]{x.edge.lethe_min_us}--\N[0]{x.edge.lethe_max_us}~$\mu$s, with a fixed cost and no iterative solver. UKF-MM is cheaper
(\N[1]{x.edge.ukf_min_us}--\N[1]{x.edge.ukf_max_us}~$\mu$s); the MPC baselines take \N[0]{x.edge.mpc_min_ms}--\N[0]{x.edge.mpc_max_ms}~ms
(CasADi-generated C with IPOPT). Every controller fits the 5-s sampling period; the supplementary material gives the per-board timings and
accelerator results.

\section{Discussion and limitations}\label{sec:discussion}
The ladder splits a learned controller's apparent advantage into three parts. The largest is information the naive baseline lacks: the monitor
delay and the noise level, which a delay bank and online noise estimation recover. About half of the rest is the patient's PK, which a
covariate model would supply. What remains is adaptation that no prior information provides: following potency changes during the case and
compensating several model errors at once. A fair comparison of learned and model-based anesthesia controllers therefore needs, besides a delay
model, the PK information the clinic would actually have; Lethe could receive the covariates too, which we did not test.

The ablation changes what the physics initialization is for. Starting from the classical controller does not produce a better policy: a network
trained without it ends as well. It makes training reliable, because the untrained policy already doses and every patient's gradient is
informative from the first iteration. The physics branch keeps its poles inside the unit circle throughout training, but the trained policy as a
whole has no closed-loop stability guarantee; performance-boosting architectures \cite{saccani2026} obtain one by construction and would be a
natural structure for the learned correction.

Clinically, Lethe's maintenance gain is small in absolute terms, below the monitor's own noise; its practical value is in hard
patients, where the time spent below BIS 40 is halved. Its induction is bang--bang, since nothing in the loss penalizes changes of the infusion.
It is weaker than UKF-MM under measurement noise beyond its training range and in long maintenance under a 60-s delay. All results are
simulated, with training and evaluation in the same model family; a structurally different PK/PD model such as Eleveld's \cite{eleveld2018},
used without retraining, is the obvious next test. BIS artefacts and opioid interaction are not modelled, the score weighting is ours, and the
baselines received far less tuning than Lethe.

\section{Conclusions}\label{sec:conclusions}
Against a ladder of model-based controllers given progressively more information, a closed-loop-trained policy for propofol anesthesia keeps a
clear advantage only where adaptation is needed beyond what prior information provides: potency changes and combined model errors, mostly in
maintenance. About half of its advantage over a delay-aware multiple-model observer is the patient's PK, which covariates supply, and the
physics initialization contributes reliability of training rather than performance. Learned controllers should be judged against baselines
given the same information.

\section*{Acknowledgments}
This work has been supported by the Portuguese Foundation for Science and Technology (FCT) through grant ISR-UC UID/00048/2025 (DOI: 10.54499/UID/00048/2025).

\bibliographystyle{IEEEtran}
\bibliography{refs}

\end{document}